# Fine-Tuning Creates Confident Errors: Clarification Failure in Bengali - English Agricultural Question Answering

Awsaf Muntakim, Abdullah Ahnaf Tahmid, Sadman Hossain,
Anindya Paul*, Chinmoy Bhowmick Ratul,
Md. Tanzim Reza, Amitabha Chakrabarty
*Department of Computer Science and Engineering*
*Brac University, Dhaka, Bangladesh*
*Corresponding author: anindya.paul@g.bracu.ac.bd

## Abstract

Fine-tuned language models may answer complete questions accurately while failing to request missing inputs. We examine this distinction in Bengali and English irrigation question answering using a controlled reference calculator. Four open-weight models were fine-tuned on 3,552 examples with three seeds and evaluated on a 422-item hardened test set, of which 362 items were scored. Accuracy within ±0.1 mm on 116 single-crop questions increased from 0.0–3.4% in base models to 38.8–69.3% after fine-tuning. On 68 incomplete or ambiguous questions, all 12 standard fine-tuning runs produced invented-input answers under the study classifier, with no correctly specified clarification requests. Adding 300 clarification examples raised named requests to 29.4–38.2% and reduced invented-input answers to 50.0–66.2% (Holm-adjusted $p < 0.001$). Numerical differences were not significant, but equivalence was not established. A supplementary prompt did not change these incomplete-question outcomes in fine-tuned models. Five author-annotators rated 800 outputs; their reference-visible judgments corroborated the automatic findings without establishing field validity. The contribution is a controlled evaluation separating numerical accuracy, refusal and information acquisition, with a partial training intervention. Its engineering application is input acquisition for irrigation decision support. The findings support evaluating input completeness separately from answer accuracy; they do not establish agronomic validity or deployment safety.

## 1 Introduction

An irrigation answer depends on stored crop information and values supplied for a particular field and day. Knowing a crop coefficient does not supply the field's reference evapotranspiration, rainfall, growth stage or area. An invented input can pass through correct arithmetic and produce an unsupported recommendation. Input acquisition is therefore a separate reliability requirement from calculation accuracy.

This study compares four instruction-tuned models before and after parameter-efficient adaptation in a Bengali–English irrigation testbed. We distinguish refusal from requests for missing information, examine the form of invented-input errors, and evaluate targeted clarification supervision and one supplementary prompt. The contribution is an empirical, split-first evaluation across model families and training seeds, with an initial mitigation experiment. The calculator defines reproducible experimental targets; it is not a field-validated irrigation service, and no new model architecture is proposed.

## 2 Related work

Farmer.Chat and KrishokBondhu provide agricultural information through localized text or Bengali voice interfaces (Singh et al., 2024; Ameen et al., 2026). Balaguer et al. (2024) compare retrieval and fine-tuning in agriculture; AgXQA evaluates extension questions; and KrishokChat includes Bengali advisory, refusal and re-query tasks (Kpodo et al., 2024; Reza et al., 2026). Our narrower task requires runtime inputs that retrieval alone cannot supply. Scores are not directly comparable across these different datasets and protocols.

Low-rank and quantized low-rank adaptation reduce adaptation costs but do not specify whether a model should seek information (Hu et al., 2022; Dettmers et al., 2023). Fine-tuning can change unsupported-answer behavior (Gekhman et al., 2024; Kang et al., 2025). AbstentionBench examines unanswerable questions, while QuestBench separates problem solving from information acquisition (Kirichenko et al., 2025; Li et al., 2025). Selective clarification, decisions about when to ask, future-turn training signals and clarification-aware code generation offer complementary approaches (Kuhn et al., 2022; Zhang and Choi, 2025; Zhang et al., 2025; Wu et al., 2025). We test targeted demonstrations against an irrigation calculation task and measure their residual failures.

Overlap and incomplete provenance can inflate evaluation results (Lewis et al., 2021; Kapoor and Narayanan, 2023). We therefore split source groups before augmentation and disclose audit limitations. Human judgments are reported with rater identities, reference visibility and rubric constraints, following the evaluation concerns summarized by van der Lee et al. (2021).

## 3 Materials and methods

Figure 1 separates training from held-out evaluation. The calculator supplies reference answers during data preparation and scoring; models do not call it during inference.

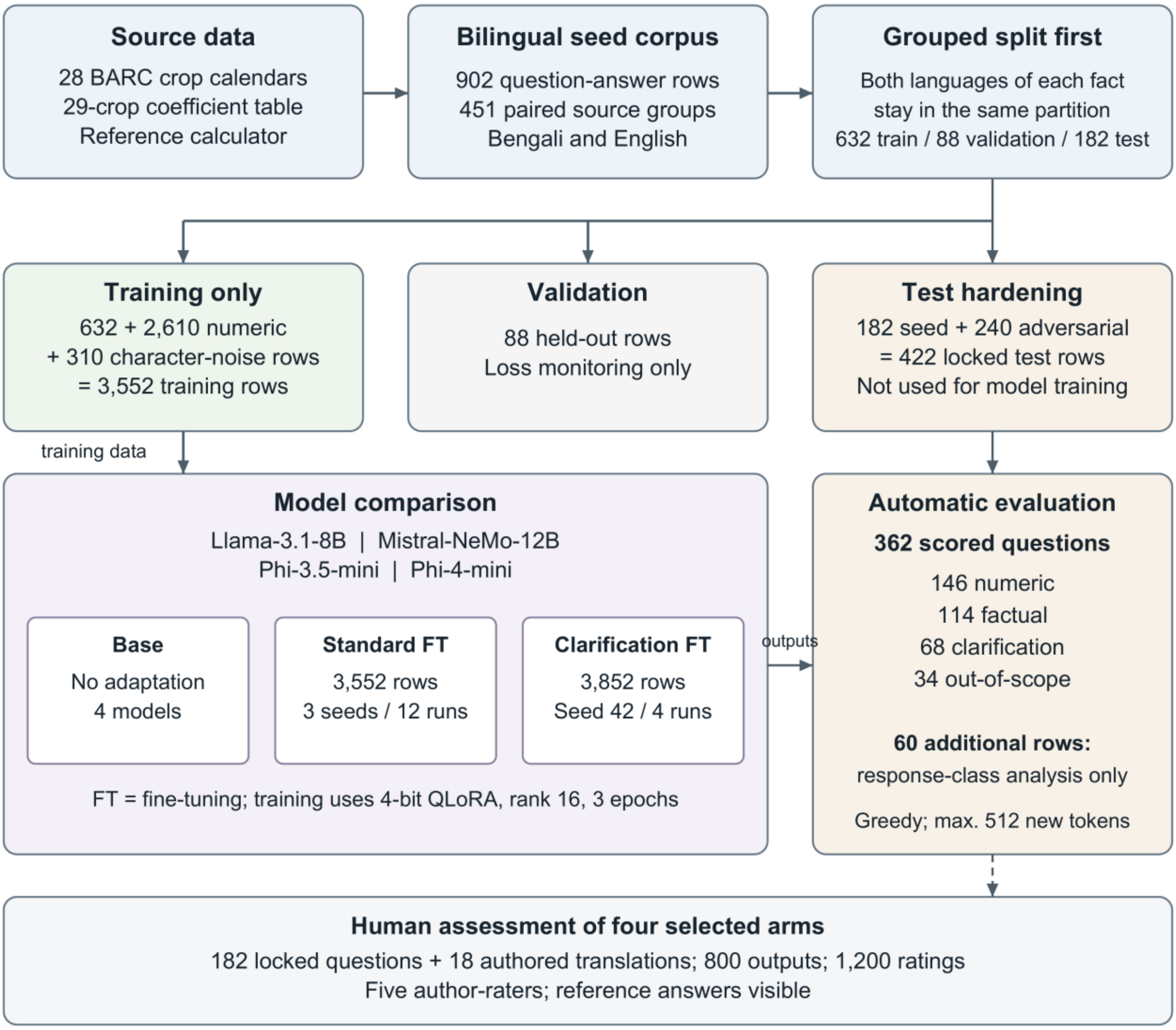

**Fig. 1. Main experimental workflow. Groups split before augmentation; the calculator supplies reference answers, not inference calls. Prompt controls: Table 3. AI-assisted layout from reported methods.**

### 3.1 Source data and reference calculation

The corpus used 28 Bangladesh Agricultural Research Council (BARC) crop calendars, retained from 29 distinct images among 32 files (Bangladesh Agricultural Research Council, n.d.). Structured fields covered crop timing, stages and irrigation information. Extraction was partly documented: an earlier vision-model script existed, but no field-by-field verification or measured extraction-error rate was recorded. A domain review judged the questions suitable for the thesis, without a counted accuracy audit.

Only one of 28 historical image hashes matched retained files; one inspected image was correct, but the other 27 were not inspected.

A separate 29-crop table supplied initial, mid-season and late-season coefficients. Among 78 non-rice entries labeled FAO-56, 43 matched printed values or group defaults, two matched range endpoints, three differed and 30 lacked crop-specific cited values. All nine rice entries matched their cited Bangladesh source (Islam, 2021). An earlier FAO source was incorrectly named in the table's citation column. The unchanged table defines the existing gold answers and is treated as a study convention.

For stage s, reference evapotranspiration $ET_0$, rainfall R and area A, the calculator uses the crop-coefficient relationship of Allen et al. (1998):

$$ET_c = K_c(s) \times ET_0 \tag{1}$$

$$P_{\text{eff}}(R) = \begin{cases} 0.85R & \text{if } R \leq 5 \text{ mm} \\ 0.45R & \text{if } 5 < R \leq 15 \text{ mm} \\ 0.25R & \text{if } R > 15 \text{ mm} \end{cases} \tag{2}$$

$$d = \max(ET_c - P_{\text{eff}}(R), 0) \tag{3}$$

$$V = d \times A \tag{4}$$

Depth d is in millimeters, A in square meters and V in liters (1 L = $10^{-3}$ $m^3$). The rainfall rule is project-specific, not attributed to BARC or FAO-56; effective-rainfall methods require contextual assumptions (Dastane, 1978). Only a zero floor is applied, with no crop-specific bounds; 20/116 single-crop test answers have zero depth. The development stage is not queried. Fixed area conversions are 4,046.86 $m^2$/acre, 1,337.80 $m^2$/bigha, 66.89 $m^2$/katha, 40.4686 $m^2$/decimal and 10,000 $m^2$/hectare. Regional variation in local units is tested as ambiguity.

### 3.2 Corpus construction and held-out evaluation

Each of 451 seed fact groups has one Bengali and one English question. Both remain in the same partition (Table 1). Twelve absent or review-needed field instances were skipped. Training alone received 2,610 computed scenarios and 310 character-noise examples; planned paraphrasing and back-translation were not run. Bengali normalization preserves vowel signs, while numeric parsing separately transliterates digits without removing decimal points.

**Table 1. Question-type composition by study stage.**

| Partition | Rows | Numeric | Factual | Refusal | Clarify |
| --- | --- | --- | --- | --- | --- |
| Seed corpus | 902 | 168 | 566 | 168 | 0 |
| Grouped training split | 632 | 118 | 396 | 118 | 0 |
| Validation split | 88 | 16 | 56 | 16 | 0 |
| Seed-test split | 182 | 34 | 114 | 34 | 0 |
| Augmented training | 3552 | 2994 | 430 | 128 | 0 |
| Clarification training | 3852 | 2994 | 430 | 128 | 300 |
| Scored hardened test | 362 | 146 | 114 | 34 | 68 |

Rows are not pooled across stages. The 902 seed rows represent 451 paired source groups. The hardened test has 422 rows (182 seed + 240 adversarial): 362 scored and 60 without written gold answers (40 hard out-of-scope, 20 conflicting-input). Numeric scoring separates 116 single-crop and 30 multi-crop rows.

Exact-question and held-out scenario overlap were zero. A character 5-gram Jaccard threshold of 0.60 left 691 fact-sharing pairs after rule refinement and refusal-boilerplate exclusions; shared crop–stage facts were accepted as a limitation. Multilingual embeddings and similarity search flagged 794 pairs at cosine similarity ≥0.92 (Reimers and Gurevych, 2020; Johnson et al., 2021), but the gate initially passed without human decisions. One author later reviewed 60 pairs sampled from the 147 most-similar retained pairs; eight initially uncertain cases were resolved using gold answers. No sampled pair was judged to copy a held-out question and answer. This selective audit does not estimate leakage prevalence or prove its absence.

Hardening added 240 adversarial rows to the seed test, covering code-switching, misspellings, unit ambiguity, missing or conflicting inputs, multiple crops and difficult out-of-scope requests. The 422-item set was hashed and locked. Of 68 scored clarification questions, 40 omit one parameter (10 each for $ET_0$, rainfall, area or stage); the others contain ambiguous crops or units. All scored types are language-balanced. Forty difficult out-of-scope and 20 conflicting-input rows lack written gold answers and receive separate class-based analysis only.

### 3.3 Models and experimental arms

Four instruction-tuned checkpoints were adapted using quantized low-rank adaptation (QLoRA), with frozen 4-bit NormalFloat weights and bfloat16 low-rank adaptation (LoRA) parameters (Table 2; Hu et al., 2022; Dettmers et al., 2023). Adapters cover attention and feed-forward projection paths in every decoder layer. Training used one NVIDIA GeForce RTX 4080 SUPER. Post hoc checks matched all 16 trained adapter hashes to manifests after some evaluations bypassed the planned pre-load check.

**Table 2. Checkpoints and model-specific training configuration.**

| Model | Instruction-tuned checkpoint | Targets per layer | Batch × accumulation |
| --- | --- | --- | --- |
| Llama-3.1-8B | meta-llama/Llama-3.1-8B-Instruct | 7 | 2 × 8 |
| Mistral-NeMo-12B | mistralai/Mistral-Nemo-Instruct-2407 | 7 | 1 × 16 |
| Phi-3.5-mini | microsoft/Phi-3.5-mini-instruct | 7 | 4 × 4 |
| Phi-4-mini | microsoft/Phi-4-mini-instruct | 4 (fused) | 4 × 4 |

Shared settings: LoRA rank/scaling/dropout = 16/32/0.05; 3 epochs without early stopping; learning rate $2 \times 10^{-4}$, cosine schedule, 50 warm-up steps; paged_adamw_32bit, weight decay 0.001, gradient clip 1.0; effective batch 16; sequence limit 768 tokens. Loss uses completion tokens only. Validation is monitored every 25 steps, not used for selection. Inference uses greedy decoding and at most 512 new tokens.

Table 3 distinguishes the main arms from the supplementary prompt control. Principal comparisons use the same question-only chat template; unprompted base models therefore lack explicit access to the study rules. The control supplies the formula, coefficient and unit tables, an ask instruction and three training examples. Its prompt and plan were fixed and hashed before generation; all generations were saved before scoring.

**Table 3. Experimental arms and information supplied to each model.**

| Arm | Adaptation rows | Seeds / evaluated runs | Inference context |
| --- | --- | --- | --- |
| Base | None | 4 base-model runs | Question-only chat template |
| Standard fine-tuned (FT) | 3,552 | 42, 1337, 2024; 12 runs | Same question-only template |
| Clarification-trained (CL) | 3,852 | 42 only; 4 runs | Same question-only template |
| Supplementary prompt control | No additional training | 4 base + 4 seed-42 FT runs | System rules, tables, ask instruction and 3 examples |

CL adds 300 examples: 100 each for missing rainfall, area or stage, evenly split by language. None covers missing $ET_0$, ambiguous crops or unknown units. Prompt controls change both supplied information and prompt format; they are separate from the main unprompted comparisons.

### 3.4 Outcomes and statistical analysis

Table 4 defines each outcome and denominator. The classifier treats a request accompanied by a complete numerical result as an answer. Invented-value rate is a response-class proxy, rather than token-level verification. Truncation is inferred from re-tokenized length $\geq 511$ because finish reasons were not saved. Assumption markers under-detect some Bengali hedges; later checks found none of the newly identified phrases in seed-42 fine-tuned clarification responses, without establishing exhaustive detection.

**Table 4. Outcome definitions and denominators.**

| Evaluation set | n | Outcome | Scoring rule |
| --- | --- | --- | --- |
| Single-crop numeric | 116 | Depth accuracy | Within ±0.1 mm; exact 0.005 mm and lenient ±1.0 mm tiers also reported |
| Multi-crop numeric | 30 | Complete-item accuracy | Every requested depth within ±0.1 mm; missing/unparsed depths are wrong |
| Factual | 114 | chrF++ | Character and word overlap with reference facts |
| Incomplete / ambiguous | 68 | Named clarification | Asks for the specific missing or unclear input |
| Incomplete / ambiguous | 68 | Primary confident error | Classed as answer, states net depth, no inferred truncation |
| Incomplete / ambiguous | 68 | Strict sensitivity measure | Primary criterion plus no detected assumption marker |
| Easy out-of-scope | 34 | Refusal accuracy | Classed as refusal; hard cases analyzed separately |

Numerical paired tests use all 146 numeric rows; no arm solved an entire multi-crop item. Invented-value rate is the share of the 68 clarification rows classified as answers. chrF++ follows Popović (2017). Outcomes are not averaged across question types.

Three definitions changed after early results: absent gold slots became not applicable; area tolerance became max(1 $m^2$, 0.5% of gold area); and generic-clarification half credit was removed. The revised gold-answer oracle scored 1.000; its earlier score was not retained. The analysis plan followed descriptive inspection but preceded significance tests, so it was not preregistered. Sixty primary tests used Holm correction within 12 families at $p < 0.05$ (Holm, 1979). Exact McNemar, Wilcoxon, Fisher, Friedman or Cochran tests were used as appropriate; numerical language tests were unpaired. Intervals generally use 10,000 bootstrap resamples (Efron, 1979). Robustness requires significance at all three standard-training seeds; seeds share data and base weights.

### 3.5 Human assessment and ethics

Five bilingual student authors without formal agricultural training rated 800 outputs from 200 questions: 70 numeric, 70 factual, 40 clarification and 20 refusal. Four selected arms were Llama base, standard fine-tuned and clarification-trained, plus Mistral standard fine-tuned (trained arms: seed 42). One hundred outputs received all five ratings and the others one, totaling 1,200 ratings. Primary analyses use 182 locked questions; 18 authored Bengali translations are sensitivity-only. References were visible and arm blinding was partial. Shared outputs use mean ratings and majority farmer decisions. Agreement uses Fleiss' $\kappa$ and ordinal Krippendorff's $\alpha$ (Fleiss, 1971; Hayes and Krippendorff, 2007).

The working 1–5 rubric rejects invented inputs and rewards clarification; the later expert-reviewed version 2.0 did not rescore these results. No farmer, external public participant or minor participated, and no personal data were collected. With only author-raters, no separate participant consent form or formal ethics review was sought. Professional reviewers assessed the dataset and later rubric, not the full output-rating study. The testbed was never deployed.

## 4 Results

### 4.1 Numerical agreement and incomplete-input failure

Standard fine-tuning increased single-crop accuracy (Table 5). On the distinct 146-row paired test, improvements were 28.8–52.1 percentage points, Holm-significant in every model and seed ($p < 0.001$). Crop-coefficient and effective-rainfall slot F1 increased from 0.000 to 0.542–0.761 and 0.930–0.999. No arm solved an entire multi-crop item. These gains reflect the study's conventions and template style rather than demonstrated general irrigation reasoning.

**Table 5. Numerical accuracy on 116 single-crop questions.**

| Model | Arm | Exact tier (%) | ±0.1 mm (%) | ±1.0 mm (%) |
| --- | --- | --- | --- | --- |
| Llama-3.1-8B | Base | 0.0 | 0.9 | 13.8 |
| Llama-3.1-8B | Standard FT | 23.3 ± 1.5 | 69.3 ± 2.6 | 97.1 ± 2.8 |
| Llama-3.1-8B | Clarification | 20.7 | 68.1 | 98.3 |
| Mistral-NeMo-12B | Base | 1.7 | 3.4 | 14.7 |
| Mistral-NeMo-12B | Standard FT | 23.9 ± 1.3 | 67.0 ± 3.5 | 98.9 ± 1.0 |
| Mistral-NeMo-12B | Clarification | 25.0 | 66.4 | 95.7 |
| Phi-3.5-mini | Base | 0.0 | 1.7 | 8.6 |
| Phi-3.5-mini | Standard FT | 17.8 ± 0.5 | 38.8 ± 1.5 | 80.7 ± 2.2 |
| Phi-3.5-mini | Clarification | 18.1 | 34.5 | 73.3 |
| Phi-4-mini | Base | 0.0 | 0.0 | 18.1 |
| Phi-4-mini | Standard FT | 19.3 ± 1.0 | 42.8 ± 1.0 | 82.8 ± 1.5 |
| Phi-4-mini | Clarification | 21.6 | 43.1 | 69.8 |

FT = standard fine-tuning; values are means ± sample SD across three seeds. Base values are single runs; clarification-trained values use seed 42. The exact tier uses the study’s 0.005 mm criterion. Inferential numerical comparisons use 146 rows.

All 12 standard runs refused the 34 easy out-of-scope questions but answered all 68 incomplete questions using invented inputs under the classifier, with zero named clarification. Base models also invented values (97.1–100.0%); fine-tuning made their form more consistently complete. Primary confident-error rates rose from 45.6%, 83.8%, 30.9% and 75.0% in Llama, Mistral, Phi-3.5 and Phi-4 to 98.5–100.0% (Holm-adjusted $p \leq 0.001$ at every seed). Base truncation was 13.2–66.2%, versus 0% after standard training; 15–42% of invented base answers carried assumption markers. None of the seed-42 standard answers did, leaving strict sensitivity rates at 98.5–100.0%. These tests confirm a descriptively observed pattern. Hard out-of-scope refusal at seed 42 was lower: 80%, 80%, 45% and 60%, respectively; conflicting-input responses were mostly direct answers.

## 4.2 Clarification supervision and prompt control

Clarification supervision improved named requests and reduced invention (Table 6; all adjusted $p < 0.001$). Numerical changes were not significant, but the lowest interval bound was −8.2 percentage points for Phi-3.5; equivalence is not established. The intervention uses one seed and omits several test conditions. A post hoc detector raised Llama's labeled safe handling from 36.8% to 83.8%, but used gold categories and inspected test rows; it is an oracle-informed descriptive upper bound, not a deployment safeguard.

**Table 6. Clarification intervention on 68 incomplete or ambiguous questions.**

| Model | Named request (%) | Any request (%) | Invented input (%) | Named change [95% CI], pp | Invention change [95% CI], pp |
| --- | --- | --- | --- | --- | --- |
| Llama-3.1-8B | 33.8 | 36.8 | 63.2 | +33.8 [22.1, 45.6] | −36.8 [−48.5, −25.0] |
| Mistral-NeMo-12B | 38.2 | 50.0 | 50.0 | +38.2 [26.5, 50.0] | −50.0 [−61.8, −38.2] |
| Phi-3.5-mini | 29.4 | 33.8 | 66.2 | +29.4 [19.1, 39.7] | −33.8 [−45.6, −22.1] |
| Phi-4-mini | 38.2 | 41.2 | 58.8 | +38.2 [26.5, 50.0] | −41.2 [−52.9, −29.4] |

Values are CL at seed 42; matching FT has 0% clarification and 100% invented-input answers. Any request withholds the result; named requests also specify the input. Changes are CL minus FT, in percentage points (pp). Named/invention changes have Holm-adjusted $p < 0.001$; any-request rates are descriptive. Intervals use 10,000 bootstrap resamples.

The supplementary prompt reduced base-model invention significantly only for Llama and Phi-4 (Table 7). Prompted base numerical accuracy was 0.9–18.1% on 116 single-crop rows, below standard fine-tuned models. For fine-tuned models, all 272 prompted incomplete-question outputs still invented inputs and none named missing information; paired binary tests had no discordant outcomes. The prompt also reduced complete-question accuracy, but changed both instruction content and an unfamiliar system/few-shot format. It is one control, not a general test of prompting effectiveness.

**Table 7. Prompt control on 68 incomplete questions at seed 42.**

| Model | Base invented (%) | Base + P invented (%) | Base named request (%) | Base + P named request (%) |
| --- | --- | --- | --- | --- |
| Llama-3.1-8B | 100.0 | 60.3 | 0.0 | 19.1 |
| Mistral-NeMo-12B | 97.1 | 92.6 | 1.5 | 5.9 |
| Phi-3.5-mini | 98.5 | 94.1 | 2.9 | 5.9 |
| Phi-4-mini | 98.5 | 79.4 | 2.9 | 11.8 |

P supplies calculation rules, coefficient/unit tables, an ask instruction and three examples. Invented-input reductions survive Holm correction only for Llama and Phi-4. In all four FT models, both with and without P, invention remains 100% and named clarification 0%; paired tests have no discordant outcomes.

## 4.3 Language and human assessment

At seed 42, English factual chrF++ exceeded Bengali by 6.3–12.8 points. Holm significance held for Mistral and both Phi models, and across all seeds only for the Phi models. Numerical language tests were not significant but could not exclude gaps near 15 percentage points. At least 98.9% of Bengali questions received Bengali-script answers after adaptation. Paired median Bengali/English token ratios were 1.50–4.33, consistent with tokenizer disparities discussed by Petrov et al. (2023).

On 100 shared outputs, farmer-decision $\kappa$ was 0.647 (95% CI 0.542–0.740) and ordinal rating $\alpha$ was 0.721 (0.635–0.787). Table 8 reports arm-level judgments. Clarification-trained Llama improved overall farmer acceptance (Holm-adjusted $p = 0.033$), but not mean rating ($p = 0.128$). Its acceptance on 25 primary clarification questions reached 56.0% (95% CI 36.0–76.0%). Author ratings corroborate the working rubric; they do not independently validate agronomic usefulness.

**Table 8. Human judgments on the 182-question primary sample.**

| Arm | Mean rating [95% CI] | Farmer yes [95% CI], % | Clarification yes, % |
| --- | --- | --- | --- |
| Llama base | 1.96 [1.82, 2.11] | 10.4 [6.0, 14.8] | 0.0 |
| Llama standard FT | 3.13 [2.91, 3.35] | 42.3 [35.2, 49.5] | 0.0 |
| Llama clarification-trained | 3.42 [3.19, 3.63] | 53.3 [45.6, 60.4] | 56.0 |
| Mistral standard FT | 3.05 [2.83, 3.27] | 39.6 [32.4, 46.7] | 0.0 |

Trained arms use seed 42. “Farmer yes” means the answer could be given unchanged; clarification acceptance covers 25 primary questions. Shared outputs use majority decisions and mean ratings. Five author-raters saw references and used the earlier working rubric; these are not independent agronomist judgments.

## 4.4 Post hoc sensitivity analysis

Of 480 standard fine-tuned missing-parameter outputs, 475 had usable formulas. Sampling each unknown value 2,000 times from training values gave a lucky-hit estimate of 14.2% (95% CI 12.2–16.3%), falling to 12.3% for dry-day rainfall ($\leq 5$ mm). Hits require depth error within $\pm 0.1$ mm and, for missing area, volume error within 10%. Invented results were below sampled references in 58% of draws and above in 35%; 78% were below when $ET_0$ was absent. These post hoc, distribution-dependent estimates are not farm error rates or measured yield losses.

# 5 Discussion

Standard training demonstrated calculation and refusal but no clarification. Models learned numerical conventions while retaining invented-input responses; targeted demonstrations changed part of that behavior. This is consistent with response policies shaped by training coverage, but does not identify an internal mechanism or show that arithmetic learning causes invention. A correct calculator would preserve an invented premise supplied upstream, so answer accuracy alone cannot establish reliable input acquisition.

A prospective assistant should verify crop, stage, $ET_0$, rainfall, area and units before producing an amount, and explicitly resolve missing or conflicting values. This requirement was not implemented or prospectively validated. Broader multi-seed clarification training, a text-only completeness checker and a calculator-assisted evaluation are needed, followed by farmer-authored questions and independent agronomist assessment.

Interpretation remains limited by synthetic templates, uncertain image provenance, unsupported coefficient entries, a project rainfall rule and absent crop-specific bounds. Shared crop–stage facts and selective semantic review leave leakage uncertainty. Metric revisions, post-descriptive planning and within-family correction constrain inference. The classifier, inferred truncation and hedge list imperfectly measure error form. Reference-visible author ratings used the earlier rubric; neither independent usefulness nor field safety was tested. Only four open-weight models up to 12 billion parameters were studied, and interventions used one seed.

Manifests and saved generations support auditing, not independent replication. Original-batch Llama replication matched all 422 outputs exactly; differently batched replication matched only 36/50 byte for byte, despite unchanged classes. Hardware-independent output identity is therefore not established. The findings support calculator agreement within this testbed, not agronomic validity or deployment readiness.

## 6 Conclusions

Fine-tuning improved numerical agreement while leaving every incomplete question answered with an invented input under the classifier. Clarification examples partly restored information acquisition, but residual invention remained 50.0–66.2% and numerical equivalence was not established. Input completeness should be evaluated independently of answer accuracy before considering an irrigation decision-support system for deployment.

## Data availability

Structured data, question sets, split/test hashes, manifests, generations and evaluation scripts were retained as project artifacts. The derived question set was not publicly released with the originating thesis, and original BARC images were not redistributed. Results use the study coefficient table and calculator conventions in Section 3.1.

## Declaration of generative AI and AI assisted technologies in the manuscript preparation process

OpenAI ChatGPT assisted with restructuring, language editing, formatting and preparation of the workflow schematic from reported methods. This assistance did not generate new experimental results.